\documentclass[10pt]{article}
\usepackage[letterpaper,margin=0.85in]{geometry}
\usepackage[T1]{fontenc}
\usepackage[utf8]{inputenc}
\usepackage{newtxtext,newtxmath}
\usepackage{amsmath}
\usepackage{bm}
\usepackage{booktabs}
\usepackage{graphicx}
\usepackage[font=small,labelfont=bf,labelsep=period]{caption}
\usepackage{placeins}
\usepackage{microtype}
\usepackage{authblk}
\usepackage[numbers,sort&compress,round]{natbib}
\usepackage{hyperref}
\usepackage{lineno}

\hypersetup{
  colorlinks=true,
  citecolor=blue!70!black,
  linkcolor=blue!70!black,
  urlcolor=blue!70!black
}

\makeatletter
\renewcommand\subsubsection{\@startsection{subsubsection}{3}{\z@}%
  {1.2ex \@plus .5ex \@minus .2ex}{-0.6em}{\normalfont\normalsize\bfseries}}
\makeatother

\makeatletter
\patchcmd{\@maketitle}{\newpage\null\vskip 2em}{\newpage}{}{}
\makeatother
\title{\textbf{Bridging Wings, Legs, and Fins: A Transformation-Free Drone \\ for Spatial Intelligence}}

\author[1]{Michael Qian Vergnolle}
\author[1]{Yunyue Wei}
\author[1]{Jinhao Xu}
\author[1]{Wanying Cao}
\author[1]{Meili Vergnolle}
\author[1,*]{Yanan Sui}
\affil[1]{Tsinghua University}
\affil[*]{Corresponding author. Email: ysui@tsinghua.edu.cn}
\date{}

\begin{document}

\maketitle
% \linenumbers

\begin{abstract}
\noindent

Flight opens three-dimensional space to drones, yet the surfaces and media they encounter offer possibilities that flight alone cannot fully exploit. A central challenge in aerial multimodal robotics is to combine the functions of wings, legs, and fins without the added mass of separate locomotion mechanisms or the delays of morphological reconfiguration. In nature, agile flying insects such as fruit flies repurpose the same structures as they transition between flight and walking. Here we extend this principle to build MetaDrone, which can fly, walk, and swim without changing its morphology. We developed a learning-based multiphysics design framework to unify these seemingly disparate functions within the meta-net, an anisotropic three-dimensional lattice. The multifunctional meta-net design enables MetaDrone to to achieve multimodal locomotion with just five actuators driving one rotor and four meta-nets. By redirecting rotor downwash, the meta-nets provide full three-axis attitude control for stable single-rotor flight. When rotated continuously, they enable omnidirectional walking on land and paddling in water. In real-world experiments, MetaDrone demonstrates versatile spatial capabilities by traversing loose sand and low shrubs, taking off directly from both land and water, and interact with objects through either leg pushing or airflow. This work links embodied design to spatial intelligence through a single morphology that changes function without changing form, unlocking seamless transitions between air, land, and water. Project page: https://lnsgroup.cc/research/MetaDrone/.

\end{abstract}

\section*{INTRODUCTION}

Wings fly, legs walk, and fins swim, each conventionally specialized for a single medium. Real-world agentic exploration rarely stays within one.
Flight offers the widest reach across these spaces but is the most energetically costly way to move \citep{schmidtnielsen1972locomotion,floreano2015drones}. A body that can only fly cannot stay long, and a body that can only walk or swim cannot go far. 
Multimodal aerial robots address this trade-off in two main ways \citep{lock2014multimodal,low2015perspectives,mintchev2016adaptive}. Some keep the airframe fixed and add a separate module for each medium, such as wheels, legs, or rolling cages for the ground or sealing, buoyancy control, and dedicated thrusters for water, adding dead weight and aerodynamic drag in flight \citep{kalantari2014hytaq,kim2021leonardo,cao2023doublebee,shin2024raven,bai2024hopcopter,bi2022nezhamini}. Others relies on discrete morph-and-lock reconfiguration, folding or latching parts into new shapes for each medium, which introduces mechanical complexity and switching delays \citep{daler2015bioinspired,sihite2023m4,shi2024mtabot,pan2025aircrawler,rockenbauer2021dipper,li2022hitchhiking,shrestha2021cyclocopter}. In both cases, every new mode brings actuators that the rotors must lift and the controller must coordinate, so versatility is paid for in flight performance.

\begin{figure}[t]
  \centering
  \includegraphics[width=0.92\textwidth]{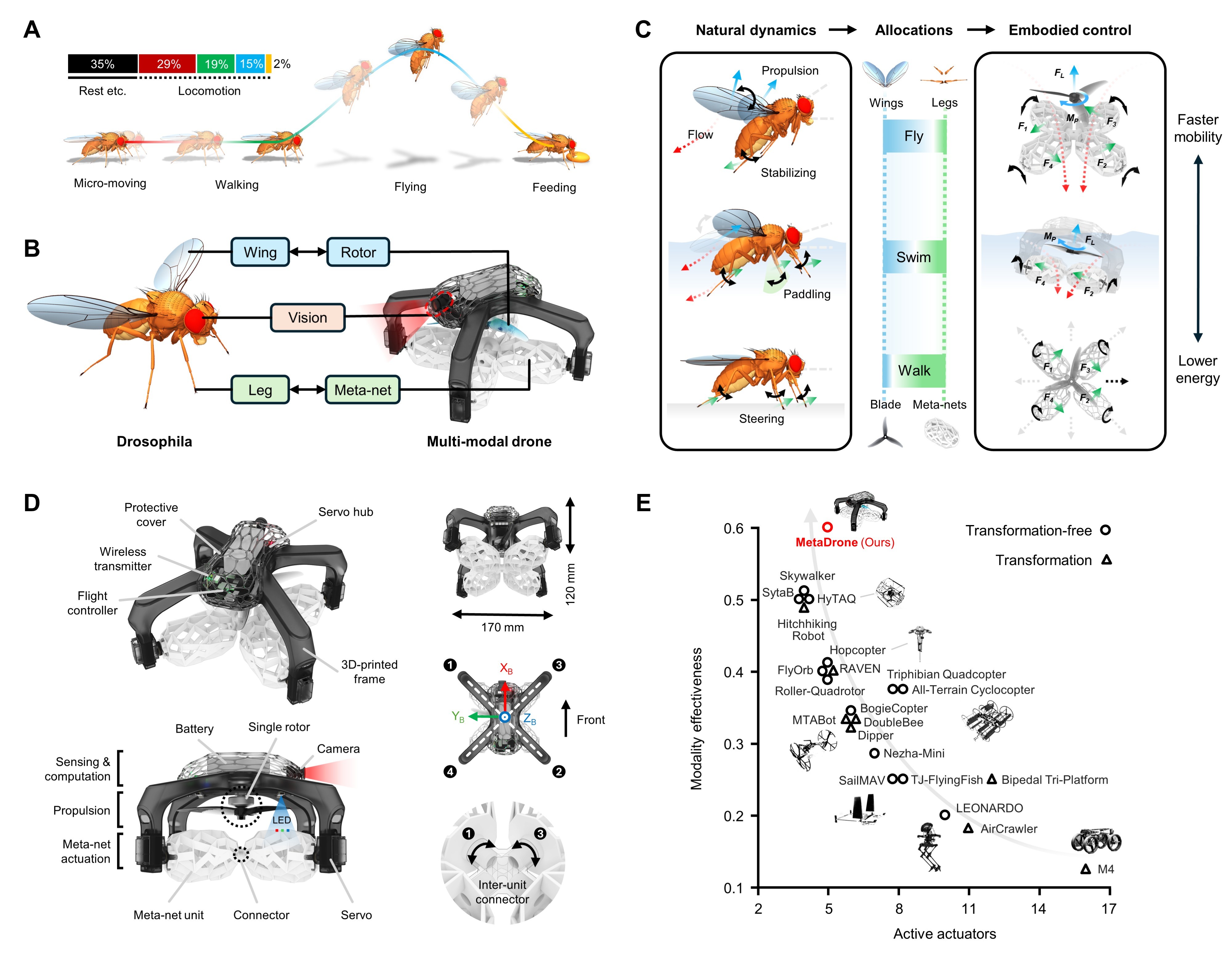}
  \caption{\textbf{Drosophila-inspired design principle enabling MetaDrone to fly, walk, and swim.} (\textbf{A}) Multimodal behaviors of an individual fruit fly. (\textbf{B}) Physical correspondence between Drosophila and Metadrone, allowing flight-essential hardware to double as multimodal locomotion organs without add-on mechanisms. (\textbf{C}) Unified multimodal dynamics in which the same rotor and meta-nets are reweighted to generate aerial lift, ground traction, and aquatic thrust. (\textbf{D}) Compact prototype integrating sensing, propulsion, and four meta-net units in a symmetric X-frame ($170~\mathrm{mm} \times 120~\mathrm{mm}$). (\textbf{E}) Modality effectiveness (locomotion domains per active actuator) versus active actuator count across transformation-free ($\circ$) and transforming ($\triangle$) multimodal aerial robots.}
  \label{fig:platform}
\end{figure}

In nature, aerial animals master complex habitats through multimodal locomotion spanning air, solid surfaces, and fluid interfaces \citep{dickinson2000animals}. Among small fliers, the fruit fly is a representative example that epitomizes this aerial multimodal strategy with far fewer specialized parts. Fruit flies place agile flight at the core of their three-dimensional mobility, executing rapid banked turns, hovering, and escape launches \citep{dickinson1999wing,fry2003aerodynamics,card2008tradeoffs}. Within the same compact body, they seamlessly interleave flight with walking, micro-moving, feeding, and resting on surfaces (Fig.~\ref{fig:platform}A) \citep{zou2011lifetime,mendes2013gait,deangelis2019manifold}, as well as paddling and launching across water \citep{ristroph2011paddling,burrows2013hydrophorus,mukundarajan2016surface,vanbreugel2017alkali,roh2019hydrofoiling,hibicke2022forcedswim}. The fruit-fly model is from the flybody model by Google DeepMind \citep{vaxenburg2025flybody}, and the behaviors are from a tephritid fruit fly \citep{zou2011lifetime}.
This versatility does not come from overpowering each medium but from adapting to it. The body is shaped in advance for the forces that it will meet, and the nervous system adjusts in real time how the body exchanges force with its surroundings, so that the medium itself carries part of the work \citep{dickinson2000animals,nishikawa2007neuromechanics,tytell2011spikes,liao2003vortices}. 

This adaptation rests on a particular organization of the body with a primary propulsor (wings) and a set of multifunctional locomotors (legs) (Fig.~\ref{fig:platform}B). Fruit fly wings generate lift and thrust in flight \citep{dickinson1999wing} and, after landing, can fan air, produce song, or paddle across water \citep{peters2017impellers,coen2014song,roh2019hydrofoiling}. Fly legs support and propel the body on surfaces \citep{mendes2013gait,deangelis2019manifold}, power takeoff \citep{card2008tradeoffs}, and deflect to shape aerodynamic drag to fine-tune posture in flight \citep{gotz1979optomotor,zanker1991coordination,berthe2015appendages}.
Complex aerial multimodal locomotion can therefore be described as the weighted cooperation of the two coupled actuator groups, whose shares of the work shift with the medium (Fig.~\ref{fig:platform}C). In each medium, each group follows its own control mode, and force arises from the interaction between that motion and the medium. This decomposition parallels descriptions of complex movement in terms of a few motor modules \citep{davella2003synergies} and low-dimensional control templates \citep{full1999templates}.  Spatial intelligence then emerges from the organized coupling of body, controller, and environment rather than in any one of them or in an accumulation of independent parts \citep{chiel1997brain,pfeifer2007selforganization,hauser2011morphological}.

Here, we transfer this organization to MetaDrone, a 300 grams transformation-free single-rotor drone that unifies the functions of wings, legs, and fins with only five active actuators. Following the Drosophila body plan, a central inverted rotor supplies the primary aerial thrust, and four servo-driven peripheral 3D meta-nets act as multifunctional legs. For dynamic meta-net control, bounded oscillation within $\pm 30^{\circ}$ steers the rotor downwash in flight, and continuous rotation provides rolling on land and paddling in water. Because one fixed net must carry out all three functions, its topology has to meet competing aerodynamic, structural, and hydrodynamic demands, while unconstrained search of three-dimensional graphs often yields self-intersecting, disconnected, or unprintable candidates. We learn the nets by physics-informed sequential optimization. The learner places nodes one by one, and embedded connectivity rules keep each network connected, non-intersecting, and printable, so that a thin-walled anisotropic meta-net can fulfill all three functions with one structure.

We achieve transformation-free multimodal locomotion with MetaDrone through the learned meta-nets, using one fixed body to fly, walk, and swim. To validate this rich exploration mobility, we perform a series of real-world experiments using a physical prototype. The single-rotor drone flies with stable attitude control, takes off directly from land and water, and uses less than 5\% of its flight power once its weight is supported by surfaces or mediums. The meta-nets also act as insect legs to support versatile locomotion over natural terrains, such as shrubs, sand, and ice spanning various roughness. The same body can collaborate with people at close range, and interact with tabletop objects by either leg pushing or airflow. By bridging wings, legs, and fins in one transformation-free body, MetaDrone gives spatial intelligence a body to explore and collaborate with people across the air, ground, and water of everyday spaces.

\FloatBarrier
\section*{RESULTS}

\subsection*{MetaDrone platform}

MetaDrone is built around the flight-first behavioral hierarchy of Drosophila. Its rolling and swimming reuse the hardware that stabilizes flight. A central inverted rotor supplies aerial thrust, and four peripheral meta-nets act as multifunctional legs. The prototype measures 170~mm across by 120~mm tall and weighs approximately 300~g, arranged in three vertical tiers inside a 3D-printed protective frame (Fig.~\ref{fig:platform}D). Sensing and computation occupy the upper tier, including the flight controller, wireless transmitter, battery, and camera. The inverted single rotor sits at the core beneath a protective cover, and four meta-net units mount on continuous-rotation servos in a symmetric X configuration around the lower perimeter. State-responsive LEDs illuminate the meta-nets below, making motion states immediately visible. A lightweight central connector braces the inner shafts so that ground-contact and rolling loads pass through the frame and keep the servo axes aligned.

Control of flight, walking, and swimming is allocated across the same rotor and meta-nets. In flight, echoing the way Drosophila deflect their legs to trim posture beside wing thrust \citep{gotz1979optomotor,berthe2015appendages}, the four meta-nets sit in the rotor slipstream and tilt within $\pm 30^{\circ}$. This redirection of the downwash cancels the rotor reaction torque and provides roll, pitch, and yaw control. In water, the nets rotate continuously as hydrodynamic fins while low-speed rotor thrust trims pitch. On land, the rotor is turned off and differential rotation of the four $45^{\circ}$ units produces omnidirectional rolling, with body weight carried by the ground. Walking and swimming therefore use the same five actuators and the same fixed airframe. Measured by modality effectiveness, the number of stably supported locomotion domains per active actuator, MetaDrone reaches 3 domains with 5 actuators (0.60 domains per actuator; Fig.~\ref{fig:platform}E).

\FloatBarrier
\subsection*{Physics-informed sequential learning of anisotropic meta-nets}

\begin{figure}[!t]
  \centering
  \includegraphics[width=\textwidth]{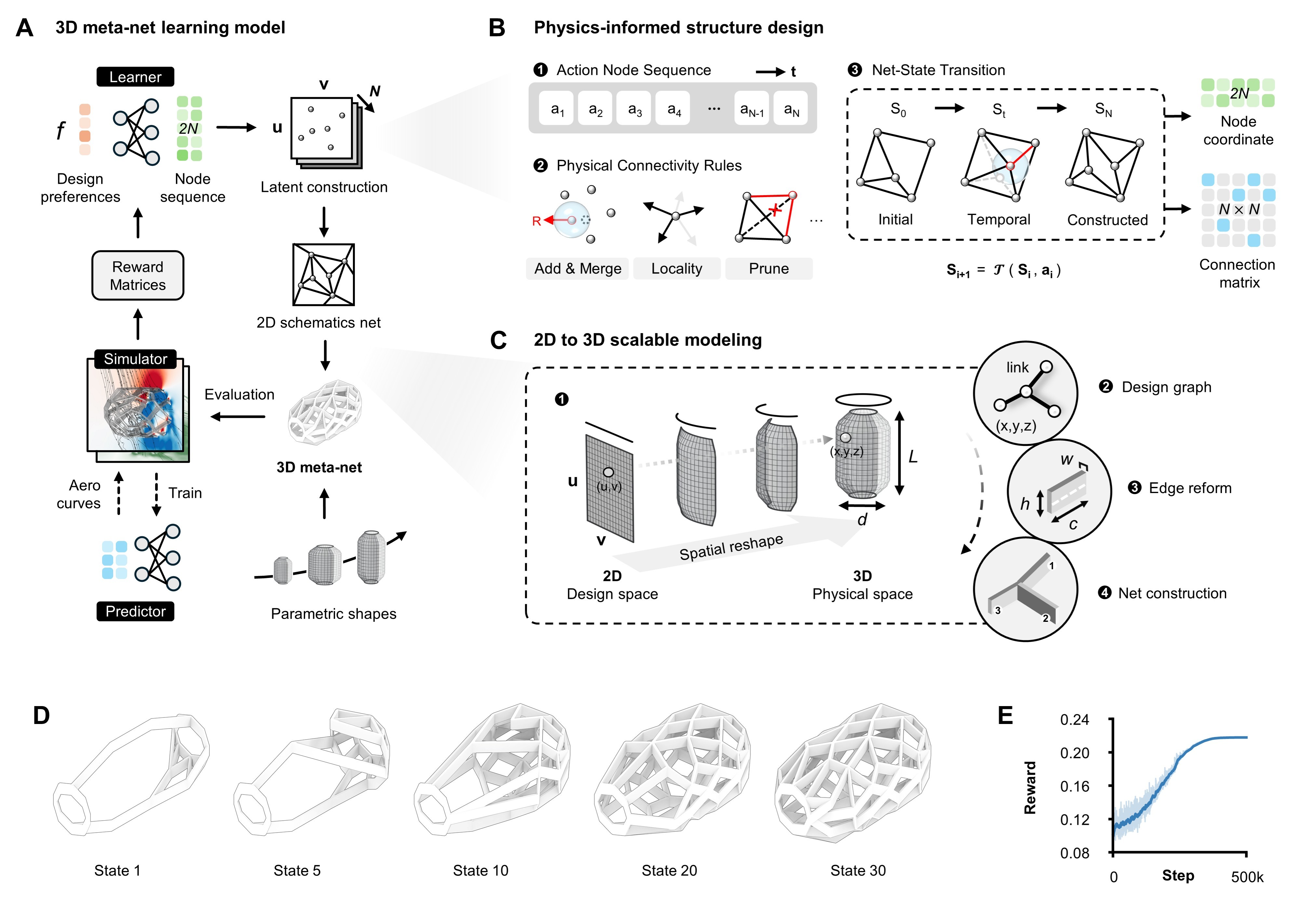}
  \caption{\textbf{Designing 3D anisotropic meta-nets via physics-informed sequential learning.} (\textbf{A}) Our optimization framework that iteratively generates, evaluates, and refines meta-net topologies toward task-specific multiphysics preferences. (\textbf{B}) Physics-informed sequential structure building that constrains each learning action to yield connected, non-intersecting, and printable topologies. (\textbf{C}) Scalable 2D-to-3D conformal modeling that converts learned planar graphs into 3D-printable anisotropic meta-net geometries. (\textbf{D}) Sequential construction of a learned 3D meta-net topology. (\textbf{E}) Total reward (averaged in dark blue) convergence of a flight-first design task.}
  \label{fig:design}
\end{figure}

While Drosophila dictates the global body plan, designing each peripheral meta-net poses a local multiphysics contradiction. As an aerodynamic control surface, each unit must deflect rotor downwash effectively with minimal mass; as a wheel, it must resist bending and torsion while maintaining a smooth rolling contour; and as a fin, it must generate directional thrust in water. Solid paddles provide flow deflection at the cost of weight and drag, whereas sparse regular cages sacrifice aerodynamic authority and contact smoothness. To resolve this trade-off, we replace a monolithic component with a discrete, assembled structure of interconnected rib-like elements, preserving both permeability and structural stability \citep{lu2023modeling}. Introducing anisotropy into this sparse assembly allows a single lightweight body to fulfill direction-dependent mechanical functions.

We realize this design through a closed-loop sequential learning framework (Fig.~\ref{fig:design}A). Conditioned on a task preference vector $\mathbf{f}$ weighting aerial, terrestrial, and aquatic objectives, a learner outputs a sequence of $N$ node actions in a planar construction space $(u,v)$. Because unconstrained 3D graph search readily yields self-intersecting, disconnected, or unprintable candidates, a physics-informed network builder maps each action $\mathbf{a}_i$ through a deterministic state transition, $\mathbf{S}_{i+1} = \mathcal{T}(\mathbf{S}_i, \mathbf{a}_i)$, governed by embedded connectivity and printability rules (Fig.~\ref{fig:design}B; see Materials and Methods). These rules ensure that the terminal state $\mathbf{S}_N$ is a connected, non-intersecting planar graph. Each candidate is then mapped onto a parametric 3D envelope and evaluated by multiphysics simulators alongside a pretrained neural aerodynamic predictor for parallel computation. To solve this high-dimensional optimization problem, the returned rewards update the policy distribution via invariant natural-gradient learning \citep{zhang2024invariantinformationgeometricmethod}. Iterating this closed loop optimizes the design toward physically valid, high-performing meta-net topologies that balance multi-modal demands.

To bridge meta-net learning with physical manufacturing, conformal 2D-to-3D mapping wraps the planar graph onto a tapered cylindrical envelope and models each link as a thin-walled rib fused at nodal junctions, producing a single 3D-printable anisotropic shell (Fig.~\ref{fig:design}C). Sequential construction of a learned meta-net begins with a sparse load-bearing frame and progressively refines it into denser flow-guiding cells (Fig.~\ref{fig:design}D). On a flight-first task, the expected multiphysics reward rises smoothly and converges with narrow variance (Fig.~\ref{fig:design}E), yielding an optimized, fabrication-ready topology alongside preference-tuned variants.

\FloatBarrier
\subsection*{Aerodynamic and multibody-dynamics simulations}

\begin{figure}[!h]
  \centering
  \includegraphics[width=0.98\textwidth]{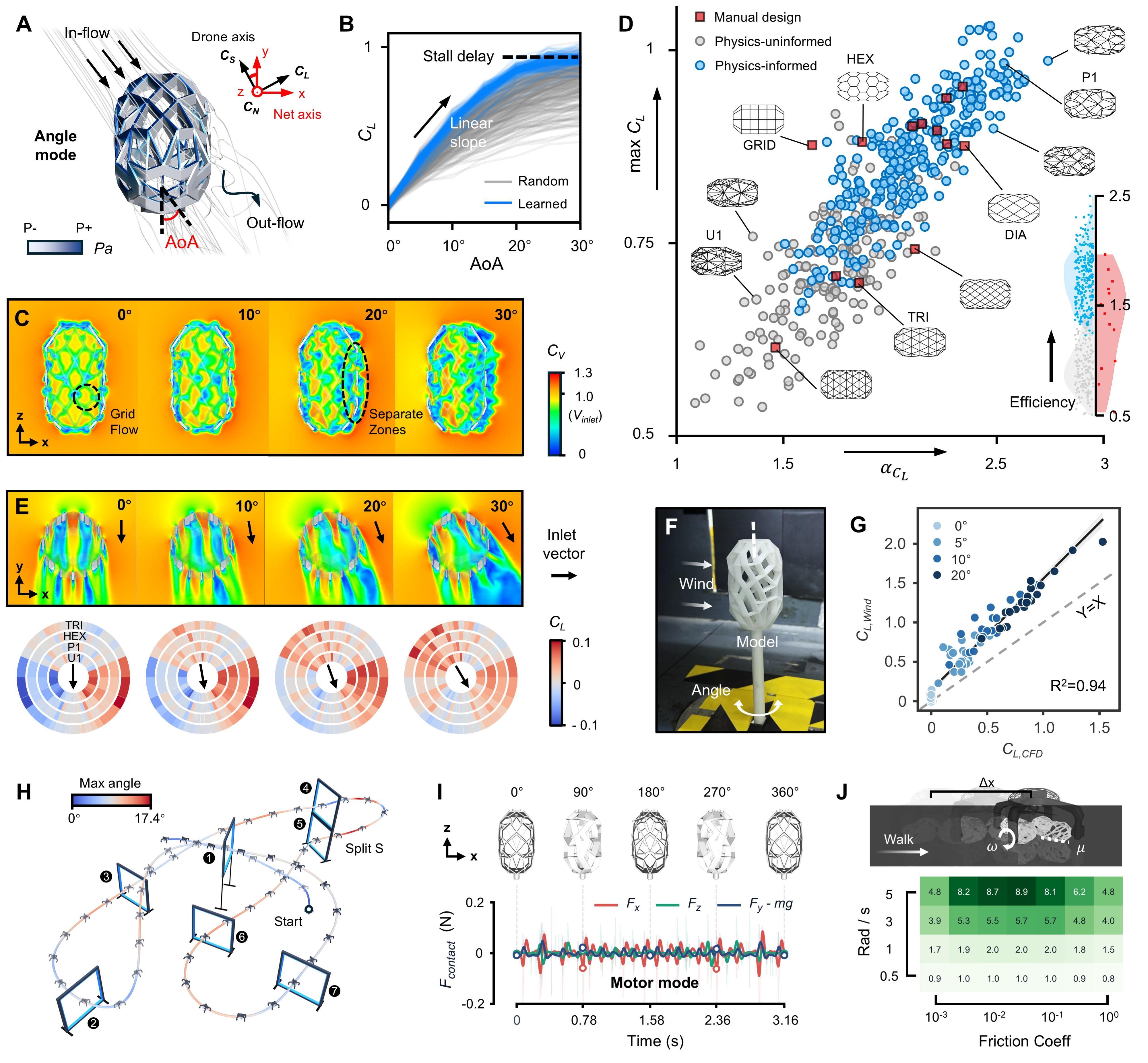}
  \caption{\textbf{Aerodynamic and multibody-dynamics simulations of learned meta-nets.} (\textbf{A}) CFD evaluation of meta-nets as flight-control vanes across angles of attack. (\textbf{B}) Learned meta-nets provide steeper control slopes and delayed stall compared with random meta-nets. (\textbf{C}) Porous ribs split the slipstream into coherent micro-channels that sustain attached flow turning. (\textbf{D}) Physics-informed learned meta-nets occupy the Pareto frontier of control force and responsiveness over manual and uninformed designs. (\textbf{E}) The learned meta-net P1 sustains coherent circumferential force generation where baseline nets fragment. (\textbf{F} and \textbf{G}) Wind-tunnel experiments validate CFD predictions ($R^2 = 0.94$). (\textbf{H}) Multibody-dynamics simulation of agile flight through a seven-gate course, including a split-S maneuver. (\textbf{I}) Open-cell meta-net boundary acts as a quasi-continuous wheel rim with bounded contact-force ripple. (\textbf{J}) Full-drone rolling remains effective across three orders of magnitude in surface friction.}
  \label{fig:forces}
\end{figure}

In the rotor slipstream, the learned meta-nets act as high-authority flight-control vanes. A useful vane turns a commanded deflection into a large and predictable control force, so the response must rise steeply with angle of attack and remain usable through the range used in flight (Fig.~\ref{fig:forces}A). Compared with randomly generated meta-nets, learned topologies sustain a steeper linear rise and delay stall, generating on average 30\% higher control force at $20^{\circ}$ (Fig.~\ref{fig:forces}B). This authority comes from the porous lattice itself. The ribs keep the deflected stream organized through the net at modest incidence, forming a sandwich structure in which high-speed channels and low-speed wakes interleave, so useful force continues to grow after a less structured surface would already have separated (Fig.~\ref{fig:forces}C).

Physics-informed sequential learning is what places the meta-nets in this high-authority regime. On the map of peak control force versus responsiveness, measured by the control slope $\alpha_{C_L} = \mathrm{d}C_L/\mathrm{d}\alpha$, learned designs occupy the high-performance frontier beyond manual lattices and beyond nets generated without physical feedback. The selected prototype P1 lies on that frontier and is also more efficient (Fig.~\ref{fig:forces}D). P1 keeps this force coherent as the inflow direction rotates, whereas baseline nets produce weaker or broken circumferential loading (Fig.~\ref{fig:forces}E). The same ranking holds physically. Printed nets measured on a rotating sting in a wind tunnel follow the computed control forces closely across the tested angles, and the measured values lie consistently above the predictions (Fig.~\ref{fig:forces}F and~\ref{fig:forces}G). The laminar simulations used for screening are therefore conservative.

The same learned nets then carry MetaDrone through agile flight and ground rolling in full-drone MuJoCo simulations of the modeled dynamics. Multibody simulations demonstrate that the four learned meta-nets enable stable, agile flight of the single-rotor airframe through demanding maneuvers on a seven-gate course based on the Swift racing track \citep{kaufmann2023champion} (Fig.~\ref{fig:forces}H). The same flow-turning that steers air is analogous in fluid, where the nets act as hydrodynamic fins. In motor mode, one net rolls through a full revolution with only small, bounded contact-force fluctuations, so the open faceted rim behaves as a nearly continuous wheel (Fig.~\ref{fig:forces}I). Forward displacement then follows an inverted-U dependence on friction, peaking at 8.9 body lengths at $\omega = 5$~rad/s near $\mu \approx 0.02$-$0.05$, while remaining reliable from icy ($\mu = 10^{-3}$) to high-grip ($\mu = 10^{0}$) surfaces (Fig.~\ref{fig:forces}J). One learned geometry therefore serves as a flight-control surface, a rolling contact, and a hydrodynamic fin.

\vspace{0.7cm}

\newpage
\FloatBarrier
\subsection*{Transformation-free multimodal locomotion}

\begin{figure}[!t]
  \centering
  \includegraphics[width=\textwidth,height=0.76\textheight,keepaspectratio]{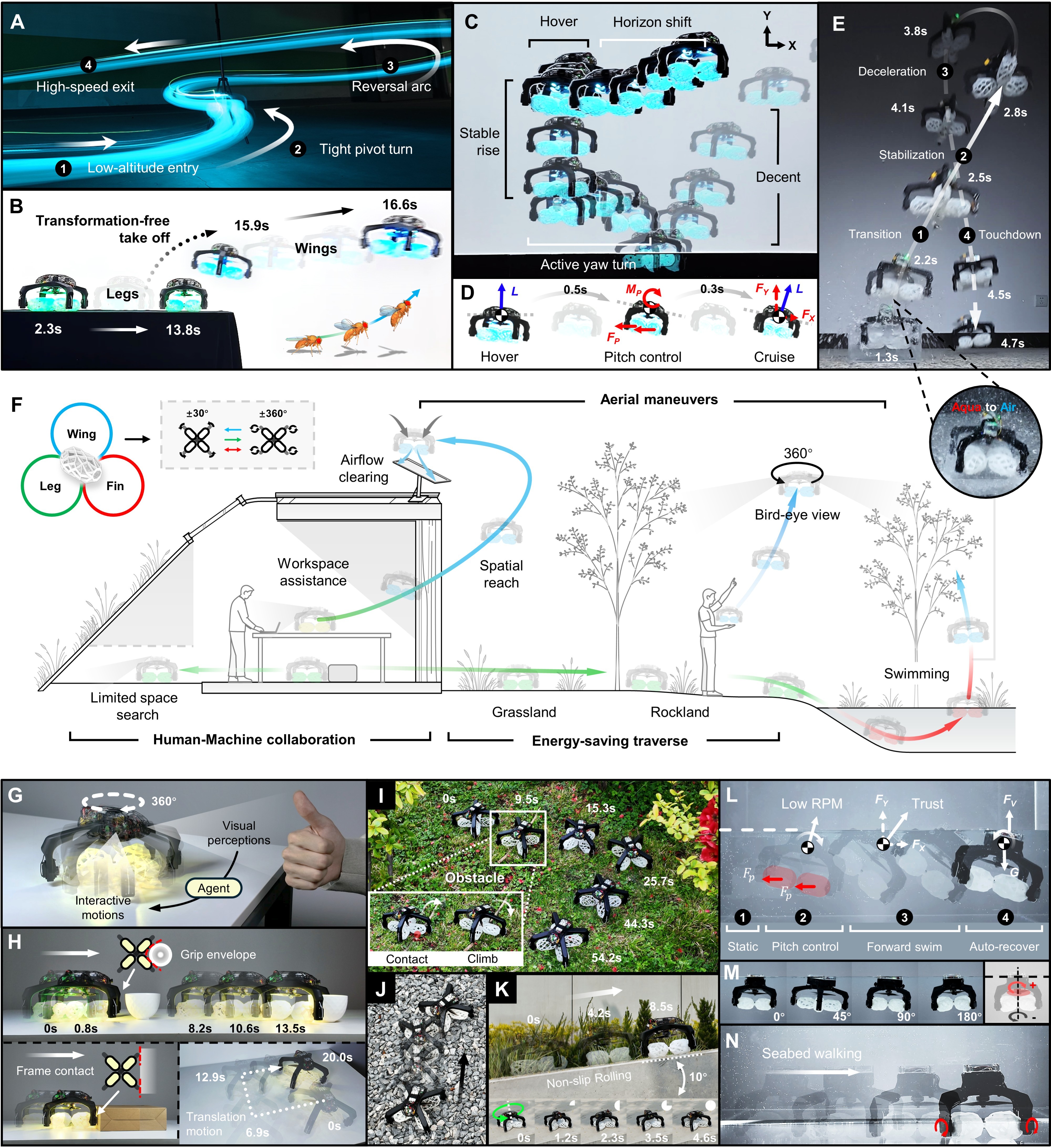}
  \caption{\textbf{Transformation-free mobility across air, land, and water in the real world.} (\textbf{A}) Agile low-altitude flight with tight turning. (\textbf{B}) Ground-to-air takeoff without reconfiguration, echoing Drosophila flight initiation. (\textbf{C}) Decoupled aerial primitives produced by differential meta-net deflection under a fixed single-rotor airframe. (\textbf{D}) Redirection of rotor lift into forward cruise thrust by pitching meta-net pairs. (\textbf{E}) Direct water-to-air transition with the same fixed embodiment. (\textbf{F}) An illustrated single-body mission space in which wing, leg, and fin roles are dynamically switched by meta-net motions. (\textbf{G}) Gesture-driven interaction through an embodied vision-language agent. (\textbf{H}) Safe rotor-off contact tasks and repeatable ground motion in human workspaces. (\textbf{I}-\textbf{K}) Energy-saving outdoor traversal over unstructured terrain. (\textbf{L}-\textbf{N}) Aquatic locomotion with the meta-nets acting as hydrodynamic fins.}
  \label{fig:mobility}
\end{figure}

On the physical prototype, the learned P1 meta-nets validate MetaDrone's flight-first capability across demanding aerial maneuvers and seamless cross-domain transitions. In low-altitude flight, the single rotor and four flow-deflecting nets complete a continuous path of entry, tight pivot, reversal, and high-speed exit (Fig.~\ref{fig:mobility}A). From rolling on the ground, the drone resets the nets to their flight angles and lifts into controlled flight, echoing the rapid ground-to-air launch of Drosophila (Fig.~\ref{fig:mobility}B) \citep{card2008tradeoffs}. In sustained flight, differential net deflections produce rise, hover, horizontal shift, descent, and yaw on a fixed body, and pitching a pair of nets redirects rotor lift into forward cruise (Fig.~\ref{fig:mobility}C and~\ref{fig:mobility}D). The same body also leaves the water directly, breaching the surface, stabilizing in air, and landing under net control (Fig.~\ref{fig:mobility}E). Flight is therefore both the primary mode and the hub that reconnects the others.

Because flight sits at the core of this repertoire, one compact body can cover a wider set of scenes by changing only how the meta-nets are driven (Fig.~\ref{fig:mobility}F). In the air, the drone transfers between places and takes a bird's-eye view. With the rotor off, the same nets roll through limited indoor spaces and assist at a workspace, including airflow clearing, and outdoors they traverse grassland and rockland before the drone swims where water is reached. These roles switch by servo motion range alone, from bounded wing deflection to continuous wheel and fin rotation.

Indoors, turning the rotor off makes close-range collaboration possible. Coupled to a vision-language agent that reads the onboard camera, MetaDrone recognizes hand gestures and responds with interactive motions, including a full turn (Fig.~\ref{fig:mobility}G). The porous net envelope then nudges everyday objects such as a cup, the frame tolerates direct contact when pushing a parcel, and the drone repeats a closed ground path (Fig.~\ref{fig:mobility}H). Rotor-off rolling therefore supports work beside people and objects.

Outdoors and in water, contact with the environment extends what flight alone can sustain. The drone rolls through dense grassland and climbs over local obstacles, crosses jagged rock, and climbs a modest slope without slipping (Fig.~\ref{fig:mobility}I to~\ref{fig:mobility}K). Entering water, the same four nets act as hydrodynamic fins. Low-speed rotor thrust combined with net angles trims pitch, drives forward swimming, and lets the floating body recover upright; differential fin rotation turns the drone through large yaw angles, and submerged contact supports walking on the tank floor (Fig.~\ref{fig:mobility}L to~\ref{fig:mobility}N). Across these settings, flight supplies reach, while rolling and swimming extend persistence and contact.

\FloatBarrier
\subsection*{Versatile spatial capabilities}

\begin{figure}[!t]
  \centering
  \includegraphics[width=\textwidth]{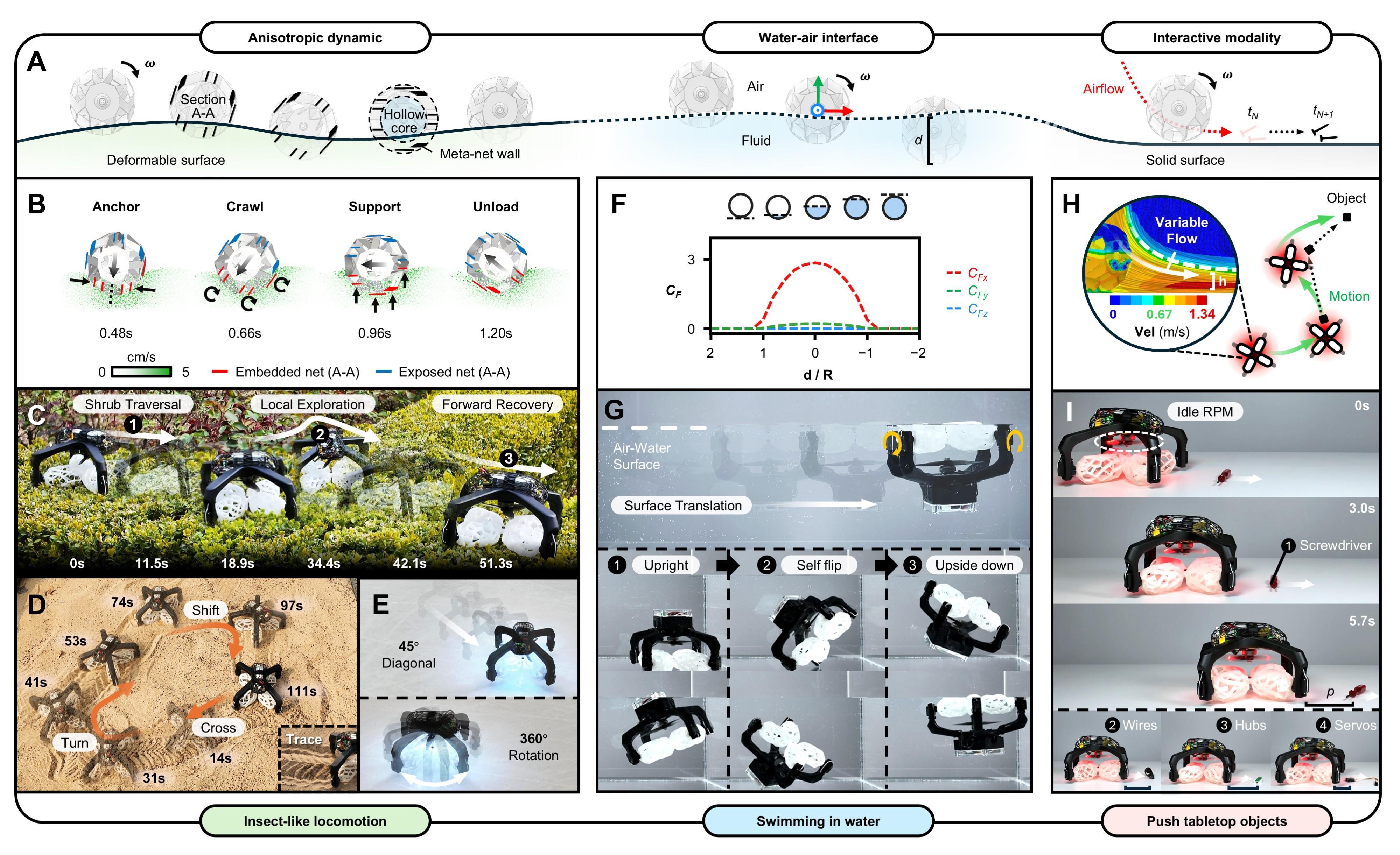}
  \caption{\textbf{Emergent meta-capabilities for locomotion, swimming and interaction.} (\textbf{A}) An illustrated physical mechanisms for anisotropic dynamic, air-water interface, and near-ground airflow interaction. (\textbf{B}) DEM snapshots of the anchor-crawl-support-unload granular traction cycle on loose sand. (\textbf{C}-\textbf{E}) Insect-like terrain traversal across dense shrubs, loose sand, and low-friction ice. (\textbf{F}) Hydrodynamic force coefficients ($C_{Fx}, C_{Fy}, C_{Fz}$) versus normalized immersion $d/R$ under rotation. (\textbf{G}) Rotor-off water-surface rotation and translation enabling quiet underwater visual observation (top), and the upright-to-inverted flipping transition on the water surface driven by forward and reverse rotor thrust (bottom). (\textbf{H}) Near-ground flow field and body-motion planning for tabletop transport. (\textbf{I}) Airflow pushing small irregular objects under idle-rotor flow.}
  \label{fig:emergence}
\end{figure}

Our physics-informed design goes beyond the three programmed locomotion modes. Because each learned meta-net is an open-celled, anisotropic 3D shell rather than a solid cylinder or flat blade, its geometry interacts with deformable terrain, fluid interfaces, and near-ground airflow (Fig.~\ref{fig:emergence}A). These interactions give the same body a general locomotion capability across yielding ground, the water surface, and nearby objects.

On deformable and low-friction ground, traction comes from the open anisotropic wall engaging the surface. As the net rolls, roughly half of it remains in air while the other half engages the ground. Discrete-element rolling on sand shows that embedded ribs catch and shear the surrounding grains, and forward travel is governed by slip (Fig.~\ref{fig:emergence}B). The upper and lower portions of the meta-net grip the ground, the left-right rib planes support the body and limit sinkage, and the hollow lattice sheds sand so that grains leave the interior as the net turns. The same interlocking lets the drone traverse surfaces of various roughness, traversing dense shrubs, cross-turning on loose sand, as well as robustly rolling on ice (Fig.~\ref{fig:emergence}C to~\ref{fig:emergence}E).

In water, partial immersion lets a rotating meta-net generate horizontal thrust at the air-water interface. This force appears when the net straddles the surface, peaks near half immersion through the large water-to-air density contrast, and is largest for the learned P1 topology, whose inclined ribs act as staggered hydrofoils (Fig.~\ref{fig:emergence}F). The drone can therefore operate inverted at the surface with the rotor off, rotating and translating while the submerged camera observes underwater, and flipping between upright and inverted postures under forward and reverse rotor thrust (Fig.~\ref{fig:emergence}G).

The downwash control used in flight is transferred here to interaction on the ground. Because omnidirectional ground repositioning by the meta-nets is paired with airflow from the central rotor, MetaDrone can also move nearby objects by directed airflow. Idle rotor downwash forms a near-ground outflow that the drone aims by omnidirectional rolling and turning, and desktop tests show that this flow transports a screwdriver and other irregular small objects (Fig.~\ref{fig:emergence}H and~\ref{fig:emergence}I). Together, ground interlocking, interface swimming, and airflow interaction show that the anisotropic flight-first body recruits terrain, fluid surfaces, and self-generated flow as part of locomotion and interaction.

\FloatBarrier
\section*{DISCUSSION}

In this work, we designed and built MetaDrone, a compact multimodal drone that can fly, walk, and swim with a transformation-free body. Following the design philosophy of Drosophila, MetaDrone has a central inverted rotor for aerial thrust, and four peripheral meta-nets for downwash in flight, roll on land, and paddle in water. These two coupled actuator groups shift their control modes and shares of the load with the medium. Spatial intelligence here sits in the meta-net as well as in the controller. With five active actuators, the transformation-free body is more versatile than bimodal transformation-free drones and more complex morphing platforms. In real-world tests, it holds yaw within $\pm 3^{\circ}$ in flight, transfers directly from land and water into the air, and uses less than 5\% of its flight power once the ground or water supports its weight.

The same morphology suits close-range work with people in limited spaces, where a compact body can carry a vision-language model while keeping disturbance to people and the setting low. A protective rotor cover and porous nets let the drone share indoor space safely. With the propeller off, it rolls through a workspace, follows gestures, pushes a cup or parcel, and uses idle downwash to move small objects without a gripper. These results show that a compact multimodal body can carry high-level intelligence into everyday spaces and act there through mobility, body contact, and directed airflow.

MetaDrone has the potential to host future Drosophila-brain-inspired controllers and foundation-model agents, because it shares Drosophila's dual-group layout and a low-dimensional motor interface across flight, rolling, and swimming. The two bodies also share similar dynamics and working principles, so brain-inspired control may face a smaller adaptation gap than control of a body with unrelated mechanics. Whole-brain connectome-based models \citep{dorkenwald2024flywire} will need corresponding robots for testing them in the real world. MetaDrone supplies that body as a compact platform on which such controllers can be examined as they coordinate flight, walking, and swimming.

Overall, MetaDrone shows that uniting bio-inspired dual-group design with physics-informed sequential learning yields a simple, versatile robotic body that turns physical environments into partners for spatial intelligence. By making body morphology itself a designed and learnable part of intelligence, this work presents a robot that can explore, persist, and act across the air, ground, and water of the physical world.

\bibliographystyle{unsrtnat}
\bibliography{references}

\end{document}